\documentclass[10pt,letterpaper]{article}
\usepackage[letterpaper,left=25mm,right=25mm,top=21.5mm,bottom=20mm,headheight=14pt,headsep=12pt,footskip=23pt]{geometry}
\usepackage[T1]{fontenc}
\usepackage{mathptmx}

\usepackage{amsmath,amssymb,graphicx,xcolor,fancyhdr,booktabs,array,hyperref}
\definecolor{plum}{HTML}{7F197B}
\definecolor{ink}{HTML}{000000}
\definecolor{muted}{HTML}{4A4F5C}
\definecolor{rulegray}{HTML}{9EA3AB}
\hypersetup{colorlinks=true,urlcolor=plum,linkcolor=plum,citecolor=plum,pdftitle={BlockFit: Fitting Block Summaries for Sparse Video Attention},pdfauthor={Runzhou Jiang, Sheng Zhang},pdfsubject={Block-sparse attention for video diffusion},bookmarksopen=true,bookmarksnumbered=false}
\fancypagestyle{front}{\fancyhf{}\fancyfoot[L]{\footnotesize\textsuperscript{*}Corresponding author.}\fancyhead[L]{\textcolor{black}{\sffamily\bfseries BlockFit}\quad\small Technical Report}\fancyhead[R]{\small }}
\renewcommand{\headrule}{\hbox to\headwidth{\color{black}\leaders\hrule height .47pt\hfill}}
\newcommand{\head}[3]{\par\addvspace{9pt}\phantomsection\pdfbookmark[1]{#2 #3}{#1}{\sffamily\bfseries\fontsize{13}{16}\selectfont\color{black}#2\if\relax\detokenize{#2}\relax\else\quad\fi#3\par}\nopagebreak}
\newcommand{\subhead}[2]{\par\addvspace{7pt}\phantomsection\pdfbookmark[2]{#1 #2}{s#1}{\sffamily\bfseries\fontsize{10}{12.5}\selectfont\color{black}\secanchor{sec#1}#1\quad#2\par}\nopagebreak}
\newcommand{\aphead}[2]{\par\phantomsection\pdfbookmark[1]{Appendix #1. #2}{app#1}{\centering\sffamily\bfseries\fontsize{13}{16}\selectfont\color{black}Appendix #1.\quad#2\par}\nopagebreak}
\newcommand{\cp}[1]{\par\begingroup\fontsize{9}{11}\selectfont #1\par\endgroup}
\newcommand{\nref}[2]{\hyperlink{#1}{#2}}
\newcommand{\secanchor}[1]{\hypertarget{#1}{}}
\newcommand{\leading}[3]{\fontsize{#1}{#2}\selectfont\setlength{\parskip}{#3}\setlength{\abovedisplayskip}{4pt}\setlength{\belowdisplayskip}{4pt}\setlength{\abovedisplayshortskip}{3pt}\setlength{\belowdisplayshortskip}{3pt}}
\newcommand{\init}{\color{ink}\leading{10}{12}{3.4pt}\setlength{\parindent}{0pt}\setlength{\emergencystretch}{1.5em}\raggedbottom}
\newcommand{\bibentry}[2]{\par\noindent\hangindent=2.27em\hangafter=1\makebox[2.27em][l]{\hypertarget{ref#1}{[#1]}}#2\par}

\newcommand{\openmath}{\setlength{\abovedisplayskip}{7pt}\setlength{\belowdisplayskip}{7pt}\setlength{\abovedisplayshortskip}{6pt}\setlength{\belowdisplayshortskip}{6pt}}
\begin{document}
\init
\thispagestyle{front}
\phantomsection\pdfbookmark[0]{BlockFit}{cover}
\vspace*{3pt}
\begingroup\centering
{\sffamily\bfseries\fontsize{17}{20.4}\selectfont\color{black}BlockFit: Fitting Block Summaries for Sparse Video Attention\par}\vspace{3pt}
{\bfseries\fontsize{10.5}{12.5}\selectfont Runzhou Jiang\qquad Sheng Zhang\textsuperscript{*}\par}
{\fontsize{10}{12}\selectfont Nanjing University of Science and Technology\par}
\endgroup
\vspace{6pt}
\begingroup\leftskip=3.5mm\rightskip=3.5mm\fontsize{9.6}{11.25}\selectfont
\textbf{Abstract}\quad In block-sparse video attention, changing a block's summary affects only the queries that read it. BlockFit uses this observation to refine Spark's summaries while keeping its routing and representative keys fixed. We sample queries as probes and compute the difference between their full and sparse attention outputs. For each block, we weight each probe's residual by the attention it assigns to that block's summary. Adjusting the representative values alone leaves the share of attention assigned to summaries unchanged. We therefore fit the values jointly with a single multiplier on the unnormalized summary weights in each head. A quadratic upper bound gives closed-form solutions for increasing and decreasing the multiplier, both from a single matrix factorization. We prove that, for the same probes and regularization, the joint fit incurs no more total squared probe error before quantization than fitting the values alone. After quantization, we retain only updates that reduce probe error relative to the original summaries. Across five Wan2.2 text-to-video scenes, BlockFit and Spark both compute 19.96\% of full block pairs exactly during sparse steps. Fitting alone improves mean PSNR over Spark by 0.952 dB. Correcting the input to the final denoising step with five consecutive latent differences adds 0.217 dB, bringing the gain to 1.169 dB. BlockFit achieves higher PSNR and SSIM than Spark in all five scenes.\par
\smallskip \textbf{Keywords} Video diffusion models, block-sparse attention, probe queries, output error, closed-form solution\par\endgroup
\head{s1}{1}{Introduction}

In video generation models with full spatiotemporal self-attention, each query attends to every token across all frames. Longer videos and higher resolutions increase the number of tokens, and the cost of attention grows quadratically with the token count. Block-sparse attention reduces this cost by evaluating only selected blocks in full.

Blocks outside this selection can still contribute to the output. \href{https://arxiv.org/abs/2607.24027v1}{Sol-Attn}~\nref{ref1}{[1]} reuses the scores computed during block selection to approximate their contributions. \href{https://arxiv.org/abs/2611.24256v1}{Spark-Attn}~\nref{ref2}{[2]}, hereafter Spark, groups tokens by attention preference and uses the mean query to construct a representative key, value, and bias for each block. Sparse attention methods differ in how they group tokens and select blocks~\nref{ref4}{[4]},~\nref{ref5}{[5]},~\nref{ref7}{[7]},~\nref{ref10}{[10]},~\nref{ref11}{[11]}. These choices determine which queries read each summary. The global mean query may poorly represent those queries. Can we fit each summary to the queries that read it while keeping the selection fixed?

Suppose query A reads a block's summary while query B attends to the same block exactly. Even if B has the larger output error, changing the summary can affect only A. How much A's output changes depends on the weight it assigns to the summary.

We introduce BlockFit, which samples queries as probes and measures the difference between their full and sparse attention outputs. \href{https://arxiv.org/abs/2608.18484v2}{SparsePR}~\nref{ref3}{[3]} uses such residuals to fit an affine correction to sparse outputs. Yet queries with identical sparse outputs can read different summaries (\nref{secB.1}{Appendix~B.1}). When fitting a block's representative value, BlockFit weights each probe residual by the attention the probe assigns to that summary. A probe that attends to the block exactly makes no direct contribution to the gradient with respect to that value.

Adjusting the values alone leaves the share of attention assigned to summaries unchanged. \href{https://arxiv.org/abs/2602.16284v2}{Attention Matching}~\nref{ref6}{[6]} first matches the unnormalized attention mass and then fits the values. BlockFit fits the values jointly with a single multiplier on the unnormalized summary weights in each head. We keep the routing and representative keys fixed. A quadratic upper bound lets us solve for both increases and decreases in the multiplier with a single matrix factorization.

Errors from earlier denoising steps can also alter the input to later steps. We separately evaluate a history correction that adjusts this input using recent changes in the latent state and the noise intervals between steps.
\head{s2}{2}{Problem formulation}

For one attention head, let $Y$ collect the full attention outputs of the probes and $U$ the representative values of the blocks. The exact terms contribute $E$, and the summaries contribute $WU$, where $W_{ib}$ is the normalized attention weight that probe $i$ assigns to the summary of block $b$. We write the sparse output, its residual, and the total weight on summaries as
\[
O=E+WU,\qquad R=Y-O,\qquad m=W\mathbf 1.\tag{\hypertarget{eq1}{1}}
\]
\clearpage
\subhead{2.1}{Which probes contribute to a block's update?}

Let $\mathcal E_i$ be the set of blocks that probe $i$ attends to exactly. If $b\in\mathcal E_i$, then $W_{ib}=0$. Holding the multiplier fixed, we differentiate with respect to the representative value $U_b$ to obtain
\[
-\tfrac12\nabla_{U_b}\left\lVert Y-E-WU\right\rVert_{F}^2
=\sum_{i:\,b\notin\mathcal E_i} W_{ib}R_i .
\]
A probe that attends to $b$ exactly drops out of the gradient, regardless of the size of its residual.

\subhead{2.2}{How scaling changes the attention distribution}

For $0<m_i<1$, let $e_i=E_i/(1-m_i)$ and $v_i=(WU)_i/m_i$. Then $O_i=(1-m_i)e_i+m_i v_i$. Only $v_i$ changes with the representative values. Scaling all unnormalized summary weights by $s>0$ gives the new summary share
\[
m'_i=\frac{s m_i}{1+(s-1)m_i}.
\]
For example, doubling the unnormalized summary weights raises the summary share from $1/2$ to $2/3$ for a query that initially splits its attention evenly. For a query that assigns only $1/4$ of its attention to summaries, the same multiplier raises the share to $2/5$.
\head{s3}{3}{Method}

For each head, we keep the routing and representative keys fixed and solve for the values and the multiplier together (\nref{Figure1}{Figure~1}).

\par\begingroup\centering\includegraphics[width=.94\linewidth]{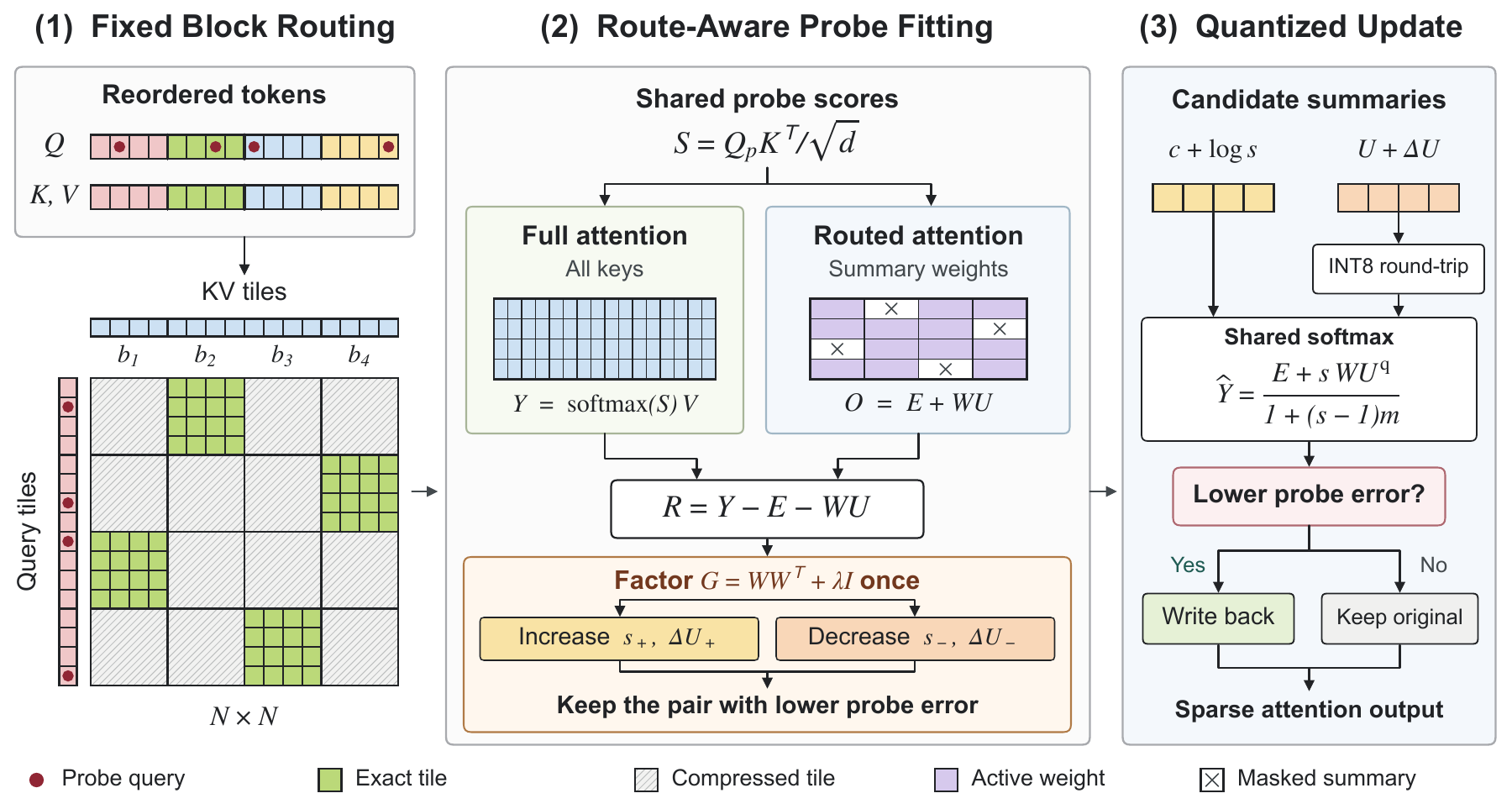}\par\endgroup

\cp{\secanchor{Figure1}\textcolor{black}{\textbf{Figure 1.}}\enspace \textbf{Fitting block summaries.} A single matrix factorization gives two candidate updates, one for each direction of change in the multiplier. We quantize the values of the candidate with lower probe error, read them back, and compare the resulting error with that of the original summaries before updating the head.}

\subhead{3.1}{Joint fitting of representative values and summary weights}

We sample probes at preset positions in the reordered query blocks, rotating the offset across blocks. For the resulting probe matrix $Q_p$, the target is $Y=\operatorname{softmax}(Q_pK^\top/\sqrt d)V$, where $d$ is the key dimension. The sparse branch computes $E$ and $W$ by normalizing the exact block scores and the biased representative-key scores together.

In \nref{Figure1}{Figure~1}, for instance, the first probe attends to block $b_2$ exactly. Since $W_{12}=0$, the first probe makes no direct contribution to the gradient with respect to $U_2$.
\clearpage
Let $s>0$ multiply all unnormalized summary weights in the head, and let $\Delta U_b$ denote the change in the representative value of block $b$. Dividing both the updated numerator and denominator by the original softmax denominator gives
\[
\widehat Y_i(s,\Delta U)=\frac{E_i+s[W(U+\Delta U)]_i}{1+(s-1)m_i}.\tag{\hypertarget{eq2}{2}}
\]
\textbf{Two-way reparameterization.} The denominator in Eq.~\nref{eq2}{(2)} depends on the probe, which complicates a direct least-squares fit. We write $s=1+u$ for an increase and $s=(1+u)^{-1}$ for a decrease, with $0\leq u\leq1$. In the latter case, multiplying the numerator and denominator by $1+u$ gives both directions the same residual form,
\[
Y-\widehat Y=\frac{R-uD-WB}{\mathbf 1+up},\quad
\begin{array}{c|ccc}
&p&D&B\\ \hline
\text{Increase }(+)&m&WU-m\odot Y&(1+u)\Delta U\\
\text{Decrease }(-)&\mathbf 1-m&E-(\mathbf 1-m)\odot Y&\Delta U
\end{array} \tag{\hypertarget{eq3}{3}}
\]
\textbf{Lemma 1 (Quadratic upper bound on the error).} In Eq.~\nref{eq3}{(3)}, $\odot$ and division act rowwise. Since $1\leq1+up_i\leq2$ in both directions, we drop the denominator and regularize with $\lambda,\gamma>0$ to obtain (\nref{secA.1}{Appendix~A.1})
\[
\left\lVert Y-\widehat Y\right\rVert_{F}^2\leq J(u,B):=\left\lVert R-uD-WB\right\rVert_{F}^2+\lambda\left\lVert B\right\rVert_{F}^2+\gamma u^2.\tag{\hypertarget{eq4}{4}}
\]
In each head, $\lambda$ depends on the mean squared row norm of $W$ and $\gamma$ on the sum of squared probe residuals.
\subhead{3.2}{Closed-form solution and error guarantees}

\textbf{Theorem 1 (Closed-form minimizer of the quadratic upper bound).} Fix the probes and routing, and let $G=WW^\top+\lambda I$ and $P=\lambda G^{-1}$. In each direction, we reduce the ridge regression problem~\nref{ref16}{[16]} to a univariate quadratic in $u$ by eliminating $B$~\nref{ref15}{[15]}. As shown in \nref{secA.2}{Appendix~A.2}, the unique minimizer of $J$ over $0\leq u\leq1$ is
\[
u^\star=\operatorname{clip}_{[0,1]}\!\left(\frac{\langle D,PR\rangle_F}{\langle D,PD\rangle_F+\gamma}\right),\qquad
B^\star=W^\top G^{-1}(R-u^\star D).\tag{\hypertarget{eq5}{5}}
\]
From Eq.~\nref{eq3}{(3)}, the two candidate value updates are $\Delta U_+=B_+^\star/(1+u_+^\star)$ and $\Delta U_-=B_-^\star$. We evaluate both candidates in Eq.~\nref{eq2}{(2)} and retain the one with the lower total squared probe error. The following results concern the continuous solution before quantization.

\textbf{Corollary 1 (Necessary and sufficient condition for strict decrease).} As shown in \nref{secA.3}{Appendix~A.3}, the selected solution strictly reduces the total squared probe error relative to the original summaries if and only if
\[
W^\top R\ne0\quad\text{or}\quad \max_{\sigma\in\{+,-\}}\langle D_\sigma,R\rangle_F>0.
\]
If the weighted residuals in any block have a nonzero sum, the value-only fit reduces the error. If they cancel out in every block, the second condition determines whether the solver can reduce the error by adjusting the multiplier.

\textbf{Theorem 2 (Error comparison between joint and value-only fitting).} For the same probes, routing, and regularization coefficients, the selected solution satisfies
\[
\underbrace{\left\lVert Y-\widehat Y^\star\right\rVert_{F}^2}_{\text{joint fit}}\leq
\underbrace{\left\lVert PR\right\rVert_{F}^2}_{\text{value-only fit}}\leq
\underbrace{\left\lVert R\right\rVert_{F}^2}_{\text{original summaries}}.\tag{\hypertarget{eq6}{6}}
\]
The key observation is that one of the two candidates always reproduces the value-only fit. Since $D_++D_-=-R$, the two numerators in Eq.~\nref{eq5}{(5)} sum to $-\langle R,PR\rangle_F\leq0$. At least one step size therefore clips to zero, leaving a residual of $PR$. Selecting the candidate with the smaller error gives the first inequality. The second follows from $0\prec P\preceq I$ (\nref{secB.3}{Appendix~B.3}).

\textbf{Shared factorization and quantization check.} For $r$ probes, we factor the $r\times r$ matrix $G$ once by Cholesky decomposition and solve the systems for $R$ and $D_+$ together. Since $D_-=-R-D_+$, we can recover $G^{-1}D_-$ directly from these two solutions.

Quantization can invalidate the first inequality in Eq.~\nref{eq6}{(6)}. We therefore encode the selected $U+\Delta U$ in INT8 at the original scale, decode it to obtain $U^{\mathrm q}$, and recompute the output in Eq.~\nref{eq2}{(2)} with these decoded values. If the result is numerically valid and improves on the original probe error for that head, we write back the quantized values and add $\log s$ to the original log bias $c$.
\clearpage
\subhead{3.3}{Adapting history correction to the noise schedule}

Errors from earlier denoising steps can change the input to the current step. In a run of $T$ steps we correct the input at $t=T-5k\ge 6$ for integers $k\ge 0$, using five new transitions each time (\nref{Figure2}{Figure~2}).

Write $x_i,x'_i$ for the FP16 latents before and after correction, with $x'_i=x_i$ at uncorrected steps. For $j=1,\ldots,5$, set $i_j=t-6+j$. We start each difference at $x'_{i_j}$ to avoid counting past corrections twice and sum in FP32.
\[
\Delta_j=x_{i_j+1}-x'_{i_j},\qquad
\delta_t=\sum_{j=1}^5\beta_{t,j}\Delta_j,\qquad
x'_t=\operatorname{FP16}(x_t+\delta_t).\tag{\hypertarget{eq7}{7}}
\]
\par\begingroup\centering\includegraphics[width=.99\linewidth]{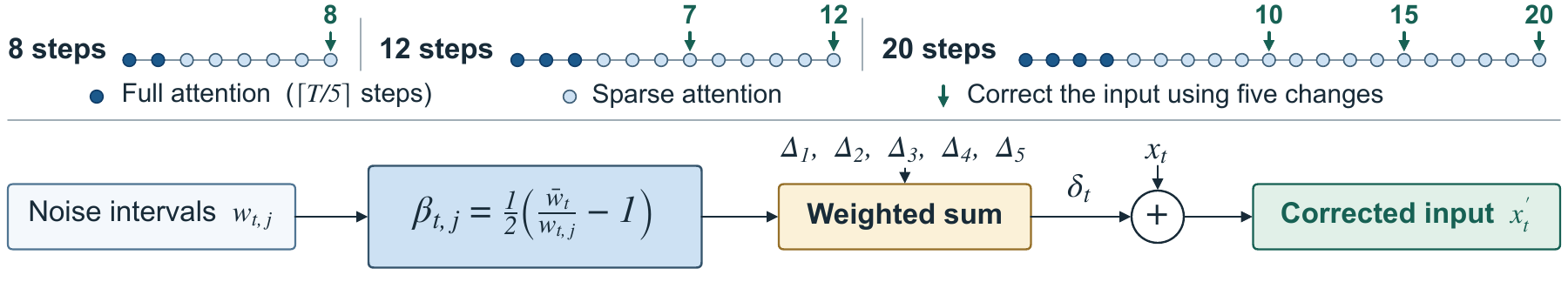}\par\endgroup

\cp{\secanchor{Figure2}\textcolor{black}{\textbf{Figure 2.}}\enspace \textbf{History correction.} We evaluate the eight-step schedule. The 12- and 20-step schedules illustrate the same rule.}

\textbf{Weights from the noise schedule.} Let $w_{t,j}=\sigma_{i_j}-\sigma_{i_j+1}>0$ be the drop in noise level over transition $j$, and let $\bar w_t=\tfrac15\sum_{j=1}^5 w_{t,j}$. Write $v_j=\Delta_j/w_{t,j}$ for the latent change per unit drop in noise. The observed displacement $\sum_j w_{t,j}v_j$ weights each rate by its interval width. Using $\bar w_t$ for every width gives the rates equal weight over the same total drop. We take half the difference between this estimate and the observed displacement.
\[
\delta_t=\frac12\sum_{j=1}^{5}(\bar w_t-w_{t,j})v_j,\qquad
\beta_{t,j}=\frac12\left(\frac{\bar w_t}{w_{t,j}}-1\right).\tag{\hypertarget{eq8}{8}}
\]
If the latent changes at a constant rate $v_j=v$, then $\delta_t=\tfrac12(5\bar w_t-\sum_j w_{t,j})v=0$ in exact arithmetic. If the noise intervals are equal, all five coefficients vanish for any trajectory.

\textbf{Eight-step schedule.} We correct the input once, just before step 8. With a flow shift of 5, the Euler schedule gives noise levels $(\sigma_3,\ldots,\sigma_8)=(15/16,25/28,5/6,3/4,5/8,5/12)$. Substituting the five successive drops into Eq.~\nref{eq8}{(8)} gives
\[
\bar w_8=\frac{5}{48},\qquad
\beta_8=\left(\frac{2}{3},\frac{3}{8},\frac{1}{8},-\frac{1}{12},-\frac{1}{4}\right).\tag{\hypertarget{eq9}{9}}
\]
\head{s4}{4}{Experiments}

\subhead{4.1}{Evaluation protocol}

\textbf{Setup.} We evaluate Wan2.2 T2V A14B~\nref{ref9}{[9]} on five English prompts from the human category of \href{https://github.com/Vchitect/VBench/blob/master/prompts/prompts_per_category/human.txt}{VBench}. Each method receives the same prompts and initial noise (seed 0). We run the model on a single RTX 5060 Ti (16 GB) with FP8 weights, LightX2V four-step LoRA v1.1~\nref{ref8}{[8]}, and eight-step Euler sampling. Each run generates 81 frames at $832\times480$, of which we output the first 80 at 16 fps. For Tables 1 and 2, we compute the history correction coefficients directly from the noise intervals using Eq.~\nref{eq8}{(8)}.

\textbf{Baselines.} We compare BlockFit with full attention, Sol-Attn, and Spark. All three sparse methods use full attention for the first two steps and sparse self-attention in all 40 layers for the remaining six. Sol-Attn uses the Triton reference implementation with 3D Morton ordering and a diagonal threshold of $\tau=1$. For each query block, Spark and BlockFit compute exact attention over 102 of 511 full blocks and the 56 trailing tokens. BlockFit also computes full attention outputs for 102 probes per head.

\textbf{Metrics.} We measure fidelity to the video generated with full attention. We compute peak signal-to-noise ratio (PSNR) from the mean squared error (MSE) of the RGB pixel values and average grayscale SSIM~\nref{ref14}{[14]} and LPIPS~\nref{ref13}{[13]} over frames. Separately, we score video quality on a 100-point scale by combining six VBench++~\nref{ref12}{[12]} metrics with the I2V Quality weights.

\textbf{Timing.} We time each configuration once per scene. DiT latency covers the eight forward passes. End-to-end time also includes encoding, decoding, and writing the video to disk. Both measurements exclude scoring.
\clearpage
\subhead{4.2}{Quantitative results}

\nref{Table1}{Table~1} reports fidelity to the full attention reference, video quality, and DiT latency for each scene. The exact fraction is the proportion of full block pairs routed to exact computation during the last six steps. It excludes the additional full attention computations for individual probes.

\cp{\secanchor{Table1}\textcolor{black}{\textbf{Table 1.}}\enspace \textbf{Text-to-video results.} Scenes A through E show people discussing blueprints, slicing a cucumber, crossing a wooden bridge, practicing dance, and lifting a kettlebell, respectively. The last four rows give each scene equal weight. Bold indicates the best mean for each metric.}

\par\nobreak\begingroup\setlength{\tabcolsep}{1pt}\fontsize{9.1}{11.8}\selectfont\renewcommand{\arraystretch}{1.155}
\noindent\begin{tabular*}{\linewidth}{@{\extracolsep{\fill}}llrrrrrrr@{}}\toprule
\textbf{Scene, duration} & \textbf{Method} & \textbf{Exact fraction} & \textbf{PSNR (dB) $\uparrow$} & \textbf{SSIM $\uparrow$} & \textbf{LPIPS $\downarrow$} & \textbf{MSE $\downarrow$} & \textbf{VBench++ $\uparrow$} & \textbf{DiT (s) $\downarrow$}\\
\midrule
A $\cdot$ 5 s & Full attention & 100.00\% & --- & --- & --- & --- & 80.2075 & 245.17\\
 & Sol-Attn & 23.79\% & 16.105 & 0.53011 & 0.18735 & 1594.50 & 80.0700 & 185.36\\
 & Spark & 19.96\% & 19.032 & 0.68917 & 0.11791 & 812.66 & 80.0479 & 163.72\\
 & BlockFit (ours) & 19.96\% & 20.989 & 0.75261 & 0.08537 & 517.86 & 79.9688 & 156.63\\
\specialrule{.28pt}{1.5pt}{1.5pt}
B $\cdot$ 5 s & Full attention & 100.00\% & --- & --- & --- & --- & 86.8613 & 233.23\\
 & Sol-Attn & 23.79\% & 15.911 & 0.53882 & 0.20671 & 1667.16 & 86.7285 & 188.84\\
 & Spark & 19.96\% & 20.070 & 0.72943 & 0.08696 & 639.90 & 86.6196 & 160.41\\
 & BlockFit (ours) & 19.96\% & 20.978 & 0.76275 & 0.08592 & 519.17 & 86.7261 & 167.93\\
\specialrule{.28pt}{1.5pt}{1.5pt}
C $\cdot$ 5 s & Full attention & 100.00\% & --- & --- & --- & --- & 85.5127 & 233.00\\
 & Sol-Attn & 23.66\% & 15.109 & 0.42373 & 0.22997 & 2005.46 & 86.1246 & 195.83\\
 & Spark & 19.96\% & 19.577 & 0.70184 & 0.09722 & 716.83 & 86.2531 & 161.26\\
 & BlockFit (ours) & 19.96\% & 20.109 & 0.72226 & 0.09311 & 634.14 & 86.4067 & 167.15\\
\specialrule{.28pt}{1.5pt}{1.5pt}
D $\cdot$ 5 s & Full attention & 100.00\% & --- & --- & --- & --- & 78.4677 & 232.38\\
 & Sol-Attn & 23.40\% & 16.583 & 0.54620 & 0.20964 & 1428.07 & 77.7791 & 188.84\\
 & Spark & 19.96\% & 22.778 & 0.78625 & 0.07910 & 343.02 & 78.7046 & 159.63\\
 & BlockFit (ours) & 19.96\% & 24.251 & 0.82552 & 0.05818 & 244.32 & 78.4752 & 157.73\\
\specialrule{.28pt}{1.5pt}{1.5pt}
E $\cdot$ 5 s & Full attention & 100.00\% & --- & --- & --- & --- & 86.4200 & 233.75\\
 & Sol-Attn & 23.10\% & 14.310 & 0.38713 & 0.26562 & 2410.49 & 86.8140 & 193.46\\
 & Spark & 19.96\% & 19.069 & 0.66773 & 0.12177 & 805.69 & 86.8713 & 160.53\\
 & BlockFit (ours) & 19.96\% & 20.045 & 0.72235 & 0.10730 & 643.56 & 86.4696 & 154.00\\
\midrule[.65pt]
Mean & Full attention & 100.00\% & --- & --- & --- & --- & 83.4938 & 235.51\\
 & Sol-Attn & 23.55\% & 15.603 & 0.48520 & 0.21986 & 1821.14 & 83.5032 & 190.47\\
 & Spark & 19.96\% & 20.105 & 0.71488 & 0.10059 & 663.62 & \textbf{83.6993} & 161.11\\
 & BlockFit (ours) & 19.96\% & \textbf{21.274} & \textbf{0.75710} & \textbf{0.08598} & \textbf{511.81} & 83.6093 & \textbf{160.69}\\
\bottomrule\end{tabular*}\par\endgroup

\textbf{Fidelity.} At an exact fraction of 19.96\%, BlockFit achieves higher PSNR and SSIM and lower LPIPS than Spark in all five scenes. The PSNR gain ranges from 0.532 dB in the bridge scene (C) to 1.957 dB in the blueprint scene (A), with a mean of 1.169 dB. Mean pixel-level MSE falls by 22.88\%, from 663.62 to 511.81. The two methods score similarly on VBench++ (83.6093 for BlockFit and 83.6993 for Spark).

\textbf{Runtime.} The eight DiT passes take 160.69 seconds on average with BlockFit and 235.51 seconds with full attention, a $1.466\times$ speedup. Compared with Spark, BlockFit takes longer in scenes B and C and less time in A, D, and E, averaging 0.42 seconds less across the eight passes. End to end, the order reverses slightly, with means of 188.33 seconds for BlockFit and 187.64 seconds for Spark. With one timing per configuration per scene, we cannot establish a consistent speed advantage over Spark.
\clearpage
\subhead{4.3}{Qualitative results}

At 4.5 seconds in the dance video (\nref{Figure3}{Figure~3b}), Spark shows two overlapping reflections of the dancer. Although the angle of the dancer's head differs slightly from the full attention reference, BlockFit preserves a single, well-defined silhouette. The resulting reflection looks more natural and more closely matches the reference.

This example illustrates how BlockFit preserves visual details with sparse attention.

\par\vspace{4pt}\vbox to 0pt{\vss\hbox{\secanchor{Figure3}}}\noindent\includegraphics[width=\linewidth]{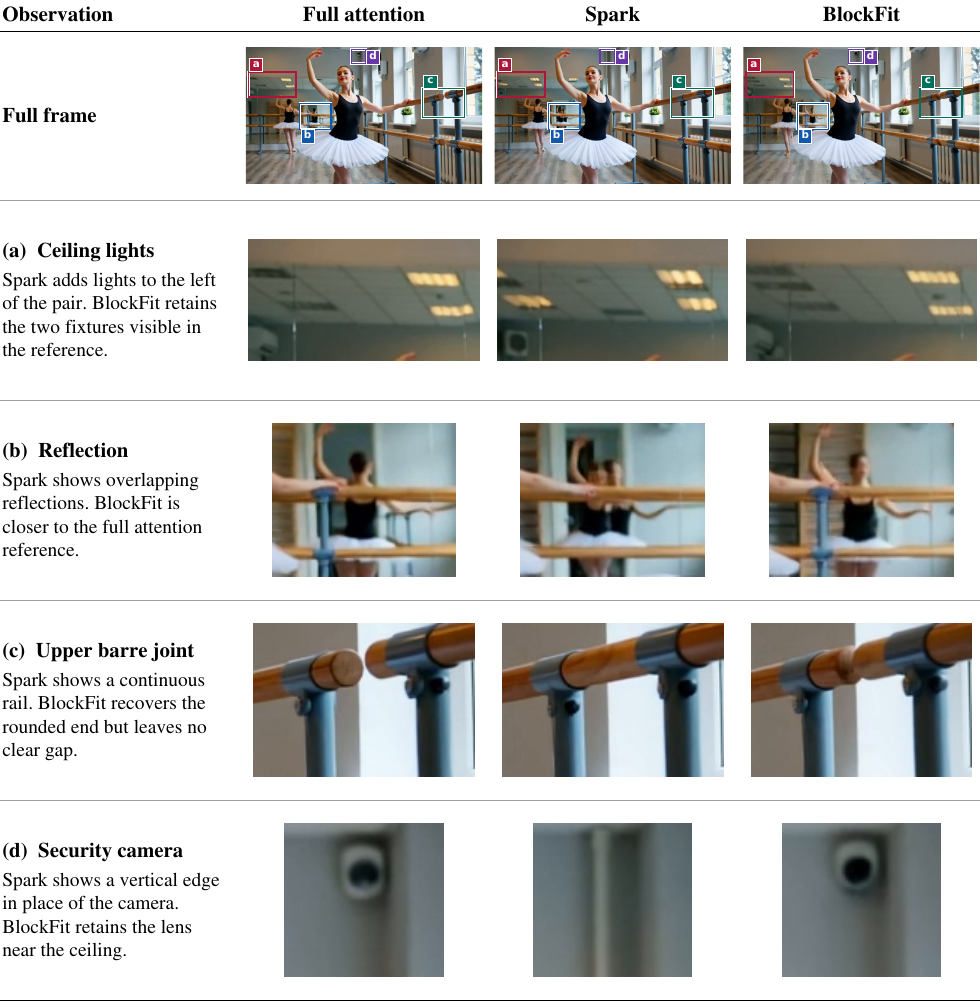}\par\vspace{3pt}

\cp{\textbf{Figure 3.}\enspace Dance video at 4.5 seconds. From left to right, the columns show results from full attention, Spark, and BlockFit. The rows below show enlarged views of the corresponding boxed regions.}
\clearpage
\subhead{4.4}{Ablation of probe fitting and history correction}

We vary probe fitting and history correction independently (\nref{Table2}{Table~2}). We compare Spark's original summaries with those obtained by solving the joint problem and checking each update after quantization. History correction applies the same weights from Eq.~\nref{eq9}{(9)} to each run's own five latent differences.

\cp{\secanchor{Table2}\textcolor{black}{\textbf{Table 2.}}\enspace \textbf{Ablation results averaged across five scenes.} The exact fraction is 19.96\% for all configurations. The first and last rows correspond to Spark and BlockFit, respectively. The best value for each metric appears in bold.}

\par\nobreak\begingroup\setlength{\tabcolsep}{1pt}\fontsize{9.25}{11.7}\selectfont\renewcommand{\arraystretch}{1.22}
\noindent\begin{tabular*}{\linewidth}{@{\extracolsep{\fill}}ccrrrrrr@{}}\toprule
\textbf{Probe fitting} & \textbf{History correction} & \textbf{PSNR (dB) $\uparrow$} & \textbf{SSIM $\uparrow$} & \textbf{LPIPS $\downarrow$} & \textbf{MSE $\downarrow$} & \textbf{VBench++ $\uparrow$} & \textbf{DiT (s) $\downarrow$}\\
\midrule
Off & Off & 20.105 & 0.71488 & 0.10059 & 663.62 & \textbf{83.6993} & 161.11\\
Off & On & 20.325 & 0.71723 & 0.10160 & 632.92 & 83.6436 & 160.38\\
On & Off & 21.057 & 0.75434 & \textbf{0.08423} & 536.91 & 83.5553 & \textbf{157.71}\\
On & On & \textbf{21.274} & \textbf{0.75710} & 0.08598 & \textbf{511.81} & 83.6093 & 160.69\\
\bottomrule\end{tabular*}\par\endgroup

Most of the PSNR gain comes from fitting the summaries. With history correction off, fitting raises mean PSNR by 0.952 dB and improves both SSIM and LPIPS in every scene. With history correction on, the PSNR gain from fitting is similar at 0.950 dB.

History correction raises mean PSNR by 0.220 dB with Spark's original summaries and by 0.217 dB with fitted summaries. In the latter case, four of the five scenes improve in PSNR, but only one improves in LPIPS. Mean LPIPS worsens slightly, rising from 0.08423 to 0.08598.
\head{s5}{5}{Conclusion}

We presented BlockFit, which combines probe fitting and history correction for block-sparse attention in video diffusion models. One of the two candidate updates to the shared multiplier always has zero step size, recovering the value-only fit. Choosing the better candidate therefore guarantees that, before quantization, the joint fit incurs no greater total squared probe error than fitting the values alone.

BlockFit and Spark computed the same fraction of block pairs exactly and had similar mean inference times. In all five scenes we tested, BlockFit matched the full attention reference more closely than Spark did, with higher PSNR and SSIM and lower LPIPS.
\head{refs}{}{References}
\begingroup\fontsize{8.9}{10.6}\selectfont\setlength{\parskip}{2.2pt}\raggedright
\bibentry{1}{H. Li et al. Sol-Attn: Accelerating Video Generation Inference via On-the-Fly Attention Sparsification. \href{https://arxiv.org/abs/2607.24027v1}{arXiv:2607.24027v1}, July 2026.}
\bibentry{2}{Z. Tang et al. Spark-H3: Adaptive Block Sparse Attention for Video Diffusion Models. \href{https://arxiv.org/abs/2611.24256v1}{arXiv:2611.24256v1}, November 2026.}
\bibentry{3}{P. Taghavi, R. Langari, and G. Pandey. Partition the Support, Reconstruct the Residual: Training-Free Sparse Attention for Video Generation and World Models. \href{https://arxiv.org/abs/2608.18484v2}{arXiv:2608.18484v2}, September 2026.}
\bibentry{4}{S. Han et al. Veda: Scalable Video Diffusion via Distilled Sparse Attention. \href{https://proceedings.mlr.press/v306/han26y.html}{\textit{ICML}}, July 2026.}
\bibentry{5}{J. Hu et al. DFSAttn: Dynamic Fine-grained Sparse Attention for Efficient Video Generation. \href{https://proceedings.mlr.press/v306/hu26p.html}{\textit{ICML}}, July 2026.}
\bibentry{6}{A. Zweiger et al. Fast KV Compaction via Attention Matching. \href{https://arxiv.org/abs/2602.16284v2}{arXiv:2602.16284v2}, May 2026.}
\bibentry{7}{W. Sun et al. VORTA: Efficient Video Diffusion via Routing Sparse Attention. \href{https://papers.nips.cc/paper_files/paper/2025/hash/0badcb4e95306df76a719409155e46e8-Abstract-Conference.html}{\textit{NeurIPS}}, December 2025.}
\bibentry{8}{ModelTC. \href{https://github.com/ModelTC/LightX2V-Wan2.2-Lightning}{LightX2V-Wan2.2-Lightning}. GitHub repository, August 2025.}
\bibentry{9}{Wan Team. \href{https://huggingface.co/Wan-AI/Wan2.2-T2V-A14B}{Wan2.2-T2V-A14B}. Hugging Face model card, July 2025.}
\bibentry{10}{P. Zhang et al. Fast Video Generation with Sliding Tile Attention. \href{https://proceedings.mlr.press/v267/zhang25m.html}{\textit{ICML}}, July 2025.}
\bibentry{11}{H. Xi et al. Sparse Video-Gen: Accelerating Video Diffusion Transformers with Spatial-Temporal Sparsity. \href{https://proceedings.mlr.press/v267/xi25c.html}{\textit{ICML}}, July 2025.}
\bibentry{12}{Z. Huang et al. VBench++: Comprehensive and Versatile Benchmark Suite for Video Generative Models. \href{https://arxiv.org/abs/2411.13503v1}{arXiv:2411.13503v1}, November 2024.}
\bibentry{13}{R. Zhang et al. The Unreasonable Effectiveness of Deep Features as a Perceptual Metric. \href{https://openaccess.thecvf.com/content_cvpr_2018/papers/Zhang_The_Unreasonable_Effectiveness_CVPR_2018_paper.pdf}{\textit{CVPR}}, June 2018.}
\bibentry{14}{Z. Wang et al. Image Quality Assessment: From Error Visibility to Structural Similarity. \href{https://www.ece.uwaterloo.ca/~z70wang/publications/ssim.html}{\textit{IEEE Trans. Image Process.}}, 13(4), 600--612, April 2004.}
\bibentry{15}{G. H. Golub and V. Pereyra. The Differentiation of Pseudo-Inverses and Nonlinear Least Squares Problems Whose Variables Separate. \href{https://doi.org/10.1137/0710036}{\textit{SIAM J. Numer. Anal.}}, 10(2), 413--432, April 1973.}
\bibentry{16}{A. E. Hoerl and R. W. Kennard. Ridge Regression: Biased Estimation for Nonorthogonal Problems. \href{https://doi.org/10.1080/00401706.1970.10488634}{\textit{Technometrics}}, 12(1), 55--67, February 1970.}
\endgroup
\clearpage
\fancyhead[L]{BlockFit\quad Mathematical appendices}
\begingroup\openmath
\aphead{A}{Probe error bounds and closed-form solutions}

We fix the probes and routing for one attention head and use real arithmetic.

\subhead{A.1}{Proof of Lemma 1 and the quadratic upper bound}

The summary multiplier in Eq.~\nref{eq2}{(2)} also changes the normalization denominator, so minimizing the squared output error directly involves a sum of ratios. Reparameterizing both directions keeps the denominator of each residual in $[1,2]$, yielding a quadratic upper bound with a closed-form minimizer.

Let $R=Y-E-WU$ and $m=W\mathbf 1$, where $W\geq0$ and $0\leq m_i\leq1$. For an increase to $s=1+u$, Eq.~\nref{eq2}{(2)} gives
\[
Y-\widehat Y=\frac{R-u(WU-m\odot Y)-W[(1+u)\Delta U]}{\mathbf 1+um}.
\]
For a decrease to $s=(1+u)^{-1}$, we first multiply the numerator and denominator by $1+u$ to obtain
\[
Y-\widehat Y=\frac{R-u[E-(\mathbf 1-m)\odot Y]-W\Delta U}{\mathbf 1+u(\mathbf 1-m)}.
\]
We substitute the definitions of $D,p,B$ from Eq.~\nref{eq3}{(3)}. Since $0\leq u,p_i\leq1$ implies $1\leq1+up_i\leq2$, we have
\[
\left\lVert Y-\widehat Y\right\rVert_{F}^2=\sum_i\frac{\|(R-uD-WB)_i\|_2^2}{(1+up_i)^2}
\leq \left\lVert R-uD-WB\right\rVert_{F}^2\leq J(u,B).\tag{\hypertarget{eqA}{A}}
\]
Each factor $(1+up_i)^{-2}$ in Eq.~\nref{eqA}{(A)} lies in $[1/4,1]$. Applying both bounds to every row and summing gives
\[
\boxed{\frac14\lVert R-uD-WB\rVert_F^2
\leq \lVert Y-\widehat Y\rVert_F^2
\leq \lVert R-uD-WB\rVert_F^2.}
\]
Thus the residual term of the quadratic surrogate $J(u,B)$ overestimates the true squared probe error by at most a factor of four. This comparison excludes the regularization terms.

\subhead{A.2}{Proof of Theorem 1 by matrix elimination}

Let $F=R-uD$, $C=W^\top W+\lambda I$, and $G=WW^\top+\lambda I$. For fixed $u$, setting the gradient of $J$ with respect to $B$ to zero gives $CB=W^\top F$. Since $CW^\top=W^\top G$, we obtain
\[
B(u)=W^\top G^{-1}F,\qquad \min_B J(u,B)=\langle F,PF\rangle_F+\gamma u^2,\qquad P=I-WC^{-1}W^\top=\lambda G^{-1}.\tag{\hypertarget{eqB}{B}}
\]
Expanding the right-hand side in $u$ gives the linear coefficient $-2\langle D,PR\rangle_F$ and the quadratic coefficient $\langle D,PD\rangle_F+\gamma>0$. We set the derivative to zero and clip the solution to $[0,1]$ to obtain Eq.~\nref{eq5}{(5)}. The implementation solves the linear systems by factorization without forming an explicit inverse.

\subhead{A.3}{Proof of Corollary 1}

Let $T=W^\top R$ and $a_\pm=\langle D_\pm,R\rangle_F$. We minimize Eq.~\nref{eq4}{(4)} in each direction and select the candidate with the smaller error after normalization. The continuous solution strictly reduces the total squared error on the probes if and only if
\[
T\ne0\qquad\text{or}\qquad\max(a_+,a_-)>0.\tag{\hypertarget{eqC}{C}}
\]
\textbf{Sufficiency.} If $T\ne0$, Eq.~\nref{eqB}{(B)} shows that even with $u=0$, the value-only fit reduces the surrogate objective to $\left\lVert R\right\rVert_{F}^2-\left\lVert C^{-1/2}T\right\rVert_{F}^2$. If $a_\pm>0$ in either direction, we set $B=0$ and take a sufficiently small positive step in that direction. The resulting first-order change in the objective is $-2u a_\pm<0$. In either case, Eq.~\nref{eqA}{(A)} implies a strict decrease in the error after normalization in at least one direction.

\textbf{Necessity.} If $T=0$ and $a_\pm\leq0$ in both directions, expanding the objective in either direction gives
\[
J(u,B)-J(0,0)=\left\lVert uD+WB\right\rVert_{F}^2+\lambda\left\lVert B\right\rVert_{F}^2+\gamma u^2-2u\langle D,R\rangle_F\geq0.\tag{\hypertarget{eqD}{D}}
\]
Since $\lambda,\gamma>0$, equality holds only at $(u,B)=(0,0)$. Both directions leave the summaries and output unchanged.\hfill$\square$

Equation~\nref{eqC}{(C)} tests only for a strict decrease in the total squared error on the probes before quantization. After quantization, we check each head as in \nref{sec3.2}{Section~3.2}.
\endgroup
\clearpage
\aphead{B}{Routing differences and the joint fit}

\subhead{B.1}{Does the original sparse output determine the update?}

\textbf{Proposition.} Two non-probe queries in the same head can have identical original sparse outputs yet receive updates in opposite directions before quantization.

\textbf{Construction.} Group both queries and keys into blocks of two adjacent rows. Use rows 1 and 3 as probes, set $d=4$, take scalar values, and let
\[
Q=2I_4,\qquad K^\top=(\log 3)L,\qquad V=2(1,-1,-1,1)^\top,\qquad
L=\begin{pmatrix}1&-1&0&0\\-1&1&1&1\\0&0&1&-1\\1&1&-1&1\end{pmatrix}.
\]
The scores are $(\log 3)L$. The off-diagonal blocks have a higher mean score than the diagonal blocks ($(\log 3)/2$ versus zero), so each query block selects its off-diagonal block for exact computation. The mean query scores every key at $(\log 3)/4$, so each representative key is the block mean, each representative value is zero, and each bias is $\log 2$.

The exact branch contributes zero to every row. Before normalization, the summary weight is 2 in every row, and the exact weights are $2,6,2,6$ in row order. All four original sparse outputs are zero, and full attention gives $(1,-4/7,-1,4/7)^\top$. On the two probes, $W=I_2/2$, $R=Y=(1,-1)^\top$, and $D_\pm=-Y/2$. Thus $\langle D_\pm,PR\rangle_F<0$, and Eq.~\nref{eq5}{(5)} gives
\[
u^\star=0,\qquad \Delta U=W^\top G^{-1}Y=\frac{2}{1+4\lambda}(1,-1)^\top .
\]
Rows 2 and 4 read different summaries, each with weight $2/(2+6)=1/4$. Their respective updates are therefore
\[
\Delta O_2=\frac{1}{2(1+4\lambda)},\qquad \Delta O_4=-\frac{1}{2(1+4\lambda)}.\tag{\hypertarget{eqE}{E}}
\]
If the update depended only on each row's original sparse output, a shared function would return $f(0)$ for both rows, contradicting Eq.~\nref{eqE}{(E)}.\hfill$\square$

\textbf{Corollary.} The residual regressor in \href{https://arxiv.org/html/2608.18484v2}{SparsePR}~\nref{ref3}{[3]} uses the sparse output as its feature. With fixed parameters, it cannot distinguish these two rows. Each update also points in the direction opposite to its true residual, so the probe error guarantee does not extend directly to other queries.

\subhead{B.2}{When is it worth adjusting the weights as well?}

\textbf{Proposition.} Fix $W,E,U,Y$ and use the same regularization coefficients for both fits. Let $J_{\mathrm{val}}=\min_B J(0,B)$ and let $J_{\mathrm{joint}}$ be the smaller of the two directional minima of the quadratic objective. Then
\[
J_{\mathrm{joint}}<J_{\mathrm{val}}
\quad\Longleftrightarrow\quad
\max\{\langle D_+,PR\rangle_F,\langle D_-,PR\rangle_F\}>0.\tag{\hypertarget{eqF}{F}}
\]
\textbf{Proof.} For either direction, let $a=\langle D,PD\rangle_F+\gamma>0$ and $b=\langle D,PR\rangle_F$. Equation~\nref{eqB}{(B)} reduces to
\[
\min_B J(u,B)-J_{\mathrm{val}}=au^2-2bu,\qquad 0\leq u\leq1.
\]
If $b\leq0$, the right-hand side has a minimum of zero. If $b>0$, it is strictly negative at $u=\min(1,b/a)$. Taking the smaller minimum gives Eq.~\nref{eqF}{(F)}. Since $D_-=-R-D_+$, the two values of $b$ sum to $-\langle R,PR\rangle_F\leq0$, so at most one direction yields a strict improvement.\hfill$\square$

\subhead{B.3}{Proof of Theorem 2 and the criterion for the summary multiplier}

Let $A=\langle R,PR\rangle_F$ and $b=\langle D_+,PR\rangle_F$. The numerators of the two step sizes are $b$ and $-A-b$. Since $A\geq0$, at least one optimal step size is zero. Both directions retain the original multiplier if and only if $-A\leq b\leq0$. We can still update the representative values by $W^\top G^{-1}R$.

When the step size is zero, the residual is $PR$. We select the candidate with the lower probe error after normalization, and the eigenvalues of $P$ lie in $(0,1]$, so
\[
\underbrace{\left\lVert Y-\widehat Y^\star\right\rVert_{F}^2}_{\text{joint fit}}\;\leq\;
\underbrace{\left\lVert PR\right\rVert_{F}^2}_{\text{value-only fit}}\;\leq\;
\underbrace{\left\lVert R\right\rVert_{F}^2}_{\text{original summaries}}.\tag{\hypertarget{eqG}{G}}
\]
After quantization, we compare the probe error only against that of the original summaries, so the first inequality in Eq.~\nref{eqG}{(G)} is no longer guaranteed.
\end{document}